\documentclass[11pt]{article}

\usepackage[preprint]{acl}

\usepackage{times}
\usepackage{latexsym}

\usepackage[T1]{fontenc}

\usepackage[utf8]{inputenc}

\usepackage{microtype}

\usepackage{inconsolata}

\usepackage[table]{xcolor}

\usepackage{graphicx}

\usepackage[utf8]{inputenc} 
\usepackage[T1]{fontenc}    
\usepackage{hyperref}       
\usepackage{url}            
\usepackage{booktabs}       
\usepackage{amsfonts}       
\usepackage{nicefrac}       
\usepackage{microtype}      
\usepackage{xcolor}         
\usepackage{enumitem}
\usepackage{amssymb}
\usepackage{multirow}
\usepackage{xcolor}
\usepackage{subcaption}
\usepackage{amsmath}
\usepackage{makecell}

\definecolor{tableheadcolor}{RGB}{181, 82, 62}
\usepackage{graphicx}

\newcommand{\method}[1]{\textsc{#1}}
\newcommand{\dataset}[1]{\textsc{#1}}

\DeclareMathOperator{\argmax}{argmax}

\usepackage{tcolorbox}
\tcbuselibrary{skins}
\usepackage{xcolor}
\usepackage[table]{xcolor} 
\usepackage{makecell}

\definecolor{lightpink}{HTML}{FFF2F2}

\definecolor{deepblue}{RGB}{0, 0, 139}
\definecolor{deepgreen}{RGB}{0, 100, 0}
\definecolor{deepred}{RGB}{139, 0, 0}
\definecolor{deeppurple}{RGB}{75, 0, 130}

\definecolor{linkblue}{HTML}{2221FC}
\definecolor{lightyellow}{HTML}{FEFDE9}
\definecolor{lightper}{HTML}{F2F2FF}
\definecolor{sum}{HTML}{FFAF59}
\definecolor{arg}{HTML}{4497B8}
\definecolor{eval}{HTML}{778BD2}
\definecolor{red}{HTML}{FF0000}
\definecolor{green}{HTML}{689157}
\definecolor{down}{rgb}{0.8, 0.0, 0.0}
\definecolor{up}{HTML}{4E9C71}
\definecolor{tabletitle}{HTML}{DAD9E4}
\definecolor{linkgreen}{HTML}{3C7E7F}

\title{Stronger Baselines for Text-Guided Protein Design}

\author{  Yifan Deng \\
  Department of Computer Sciences, University of Wisconsin-Madison\\ 
  Morgridge Institute for Research\\
  \texttt{yifand@cs.wisc.edu}
  \AND 
  Xiao Luo \\
  Department of Statistics, University of Wisconsin-Madison\\ 
  \texttt{xiao.luo@wisc.edu}
  \AND
  Anthony Gitter \\
  Department of Biostatistics and Medical Informatics, University of Wisconsin-Madison\\
  Department of Computer Sciences, University of Wisconsin-Madison\\
  Morgridge Institute for Research\\
  \texttt{gitter@biostat.wisc.edu}}

\begin{document}

\maketitle

\begin{abstract}
Conditional protein design aims to generate protein sequences that satisfy functional requirements.
Text-guided protein design specifies those functional constraints using natural language.
Recent approaches usually train large generative models, including structure-conditioned sequence decoding and text-to-sequence generation, for this problem.
Despite the progress in this style of multi-modal modeling, evaluating candidate protein designs in this open-ended setting almost always relies on computational surrogates, 
making it difficult to assess what these benchmarks establish about protein-design capability.
We illustrate how widespread evaluation metrics, like a sequence-function alignment score, do not distinguish conditional generation from much simpler strategies.
A naïve retrieval baseline that returns the protein associated with the most similar training description outperforms large generative models on \dataset{Mol-Instructions} and performs comparably on \dataset{CAMEO}, two datasets pairing protein function descriptions with sequences.
Additional baselines that locally optimize the retrieved protein sequence with protein language model infilling or Markov chain Monte Carlo
further improve sequence novelty while preserving text-protein alignment. 
These baselines demonstrate the ease of satisfying existing computational criteria.
Our results show that progress in text-based protein design cannot be established with these existing computational surrogate metrics alone and that retrieval and local optimization controls can inform both methods and metrics development. 
\end{abstract}

\section{Introduction}
\label{sec:intro}

\begin{figure*}
    \centering
    \includegraphics[width=1.0\linewidth]{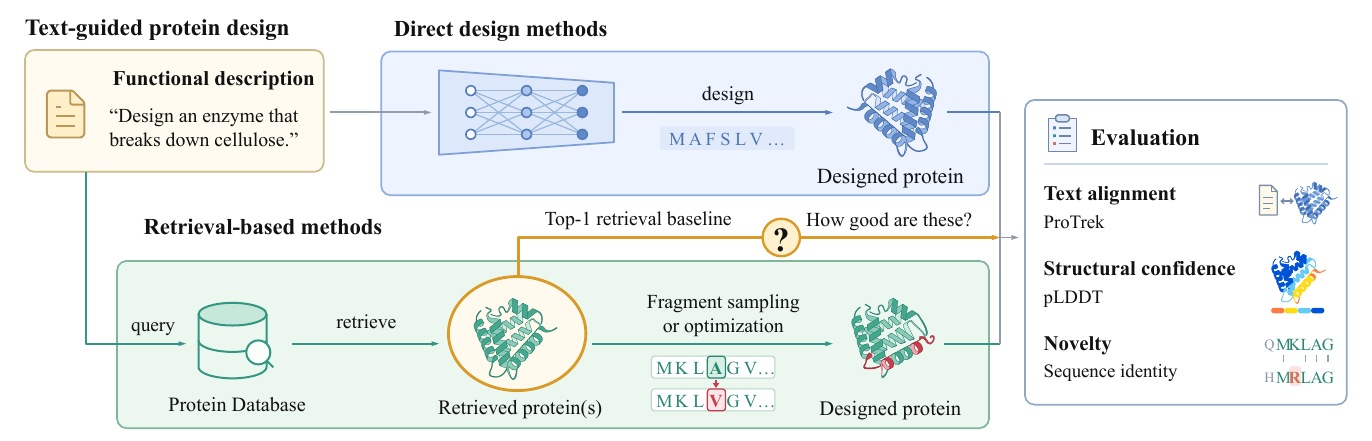}
    \caption{Text-guided protein design methods follow one of two major architectures. Direct design includes multi-modal models that generate protein structures or sequences. Retrieval-based methods first search natural protein sequence databases for proteins or components matching the query text. Then, they optimize or complete the retrieved elements. The green pathway illustrates this general workflow. The designed protein illustrates local sequence modification, with green representing residues retained from the retrieved sequence and red representing modified residues. The orange bypass highlights our Top-1 retrieval baseline, which directly evaluates the highest-ranked retrieved protein without modification. Evaluation metrics compare the text-protein alignment, protein structure prediction confidence, and novelty with respect to natural proteins.}
    \label{fig:overview}
\end{figure*}

Conditional protein design generates amino acid sequences or structures that satisfy user-specified constraints or exhibit desired properties~\citep{doi:10.1126/science.ads0018, Ingraham2023_chroma, madani2023large}. Depending on the application, the conditioning signal may describe sequence-level properties~\citep{pmlr-v97-brookes19a}, specify a target structure or structural constraint~\citep{3618408.3620189}, encode a desired function or biological context~\citep{madani2023large}, or combine objectives~\citep{merchant2026highlevel}.
Such conditioning enables protein generation to move beyond unconditional sampling toward particular biological objectives.
While these formulations generally rely on predefined and task-specific conditioning signals, natural language provides a flexible and unified interface for specifying diverse, high-level, and compositional design objectives.  The task has become an emerging challenge at the intersection of computational biology and natural language processing.
Given a textual description of a protein's function, subcellular location, or catalytic activity, the goal is to produce an amino acid sequence that satisfies these requirements.
Recent work has proposed increasingly sophisticated generative models for this task: ProDVa~\citep{prodva} learns a dynamic vocabulary over protein fragments, Pinal~\citep{pinal} conditions a structure generator on text followed by structure-to-sequence translation, ProteinDT~\citep{proteindt} aligns text and protein representations via contrastive learning before decoding, BioT5+~\citep{biot5plus} fine-tunes a text-to-sequence transformer, and PAAG~\citep{paag} augments generation with protein annotations.

Despite this progress, a fundamental question remains underexplored: \emph{do these generative methods outperform simple baselines?}
In particular, the training corpora for text-guided protein design (e.g., \dataset{Mol-Instructions} with $\sim$200k text-protein pairs) are derived from protein databases where many functional descriptions map to highly similar proteins.
A trivial baseline, retrieving the training protein whose text description is most similar to the query, could exploit this structure without any generation at all.

This situation parallels a recent finding in the reverse direction.
\citet{wu2025rethinking} showed that simple retrieval baselines outperform fine-tuned large language models (LLMs) on existing protein captioning benchmarks, but attributed much of this advantage to substantial train-test leakage. After constructing an out-of-distribution benchmark designed to remove such leakage, the advantage of pure retrieval largely disappeared. Here, we examine whether retrieval remains competitive for the reverse task, which is text-guided protein design (Figure~\ref{fig:overview})\footnote{This work extends our workshop paper~\cite{deng_stronger_2026}.}. Through evaluations on the \dataset{Mol-Instructions} and \dataset{CAMEO} benchmarks, we find:

\begin{enumerate}
    \item \textbf{Top-1 retrieval dominates generative methods.} A nearest-neighbor baseline using PubMedBERT text embeddings outperforms ProDVa by +7.86 ProTrek score units and Pinal by +5.50 on \dataset{Mol-Instructions}.

    \item \textbf{Retrieval remains strong as train-test similarity decreases.}
    Restricting evaluation to test proteins with <50\% sequence identity and stratifying examples by text-embedding similarity do not eliminate the performance gap.

    \item \textbf{Previous generative methods have low sequence novelty.} MMseqs2 analysis against UniRef50 reveals that all methods produce sequences with 67-82\% average identity to known proteins. Both Pinal (74.6\%) and ProDVa (79.4\%) are comparable to retrieved sequences (79.9\%), with hardly any truly novel proteins ($<$30\% identity). 
\end{enumerate}

Our findings motivate two important controls for evaluating generative models in text-based protein design: retrieval and retrieval followed by local optimization.

\section{Related Work}
\label{sec:related}

\textbf{Sequence-Structure-Text Alignment.}
ProTrek~\citep{su2024protrek} is a trimodal representation model that maps protein sequences, Foldseek~\citep{van2024fast} 3Di structure tokens, and natural-language functional descriptions into a shared embedding space. It uses contrastive learning to align matched sequence-structure, sequence-text, and structure-text pairs while separating mismatched pairs, thereby supporting retrieval across all three modalities. For a text $t$ and sequence $s$, the ProTrek score is computed as the dot product between their normalized text and sequence embeddings, scaled by the learned temperature parameter. A higher score indicates stronger text-sequence compatibility according to ProTrek's learned representation, but it is not a calibrated probability or direct evidence of experimental protein function.

\noindent\textbf{Text-Guided Protein Design.}
Chroma~\citep{Ingraham2023_chroma} was among the earliest generative protein models to support text-guided protein design. Its protein captioning model estimated the likelihood of natural-language descriptions given protein structures, and its gradients guided the structural diffusion model.
ProteinDT~\citep{proteindt} introduced a three-stage framework consisting of contrastive text-protein alignment, a facilitator module, and a sequence decoder trained on SwissProtCLAP (441K pairs).
BioM3~\citep{Praljak2024.11.11.622734} extended ProteinDT with protein family contrastive alignment, an improved facilitator, and a text-conditioned order-agnostic autoregressive diffusion decoder. 
\dataset{Mol-Instructions}~\citep{molinst} constructed a benchmark for text-guided protein design 
and fine-tuned Llama family models~\citep{touvron2023llama2openfoundation} on the text-protein pairs.
BioT5+~\citep{biot5plus} extended the T5 architecture with special protein tokens for multi-task biological language modeling.
NatureLM~\citep{NatureLM2025} extended Mixtral~\citep{mixtral} through continual pre-training on heterogeneous scientific data and subsequent instruction tuning, enabling direct generation of protein sequences from natural-language specifications. 
BioMatrix~\citep{pei2026biomatrix} extended Qwen3~\citep{qwen3} through multimodal continual pre-training, unifying natural language with protein sequences and discretized 3D structures in a shared token space for autoregressive protein understanding and design.
PAAG~\citep{paag} augmented protein generation with multi-level domain alignment from textual annotations.
ProtoCycle~\citep{ge2026protocyclereflectivetoolaugmentedplanning} showed that directly fine-tuning an LLM yields only modest improvements in text-protein alignment. 
Instead, it used the LLM as a planner with specialized protein tools for sequence design and evaluation.
VibeProteinBench~\citep{seo2026vibeproteinbenchevaluationbenchmarklanguageinterfaced} evaluates language-interfaced protein design across protein recognition, engineering, and de novo generation tasks, with an emphasis on following natural-language design specifications.
Prompteina~\cite{lee_prompteina_2026} extends Proteina-Complexa~\cite{didi_complexa_2026}, generating all-atom protein structures through text prompts that support both full protein and residue-specific properties.
We introduce ProDVa~\citep{prodva} and Pinal~\citep{pinal} in Section~\ref{sec:baselines}.

\noindent\textbf{Retrieval vs.\ Generation in Protein Tasks.}
The tension between retrieval-based and generation-based approaches is well-established in natural language processing~\citep{lewis2020retrieval} but has only recently been examined in text-related protein science.
\citet{wu2025rethinking} demonstrated that retrieval-based methods outperform fine-tuned LLMs for protein-to-text generation tasks (the reverse direction of our study), identifying severe data leakage in existing benchmarks.
Their RAPM framework combines retrieval with LLM reasoning for protein understanding.
Concurrent work in GROVE~\cite{liang_grove_2026} uses PDFBench to evaluate protein generation~\cite{kuang_pdfbench_2026}.

\section{Methods and Evaluation}
\label{sec:methods}

We evaluate five strategies for mapping text descriptions to protein sequences (Figure~\ref{fig:overview}).
Two are contemporary generative methods, ProDVa and Pinal, that span distinct modeling strategies and performed well in their respective evaluations.
Three are baselines we propose: simple Top-1 retrieval and two types of local optimization from the retrieved sequence, ESM-2 Infill and Markov chain Monte Carlo (MCMC).

\subsection{Top-1 Retrieval Baseline}
\label{sec:top1}

Motivated by ProDVa's retrieval-based design, we first examine how well a simple Top-1 retrieval approach performs. Given a text query $t$, we encode it using PubMedBERT~\citep{pubmedbert,mezzetti2026pubmedbert} embeddings to obtain a dense vector $\mathbf{e}_t$.
We pre-compute text embeddings for all training-set instructions and build an embedding database for nearest-neighbor search.
At test time, we retrieve the training protein whose instruction embedding has the highest cosine similarity to $\mathbf{e}_t$:
\begin{equation}
    s^* = \arg\max_{s_i \in \mathcal{D}_{\text{train}}} \cos(\mathbf{e}_t, \mathbf{e}_{t_i}),
\end{equation}
where $t_i$ is the instruction associated with training protein $s_i$.
This baseline requires no training and no generation.

\subsection{Retrieval-augmented Baselines}
The ProTrek score described above has been used previously as a primary evaluation metric to assess whether a generated protein sequence aligns well with the input text description.
Pinal used ProTrek to filter its augmented training examples.
We use ProTrek even more directly, assessing baseline methods that locally optimize a sequence using the ProTrek score.
These retrieval-augmented baselines, which access the same ProTrek score used for evaluation, test how well this and other evaluation metrics can be satisfied through local optimization.

\noindent\textbf{ESM-2 Infill.}
\label{sec:esm2}
ESM-2~\citep{lin2023evolutionary} is a protein language model trained on millions of sequences via masked language modeling.
To introduce sequence diversity while preserving the structural scaffold of retrieved proteins, we propose a simple post-retrieval editing step.
Given the retrieved sequence $s^*$, we:
\begin{enumerate}
    \item For each masking rate $\rho \in \{5\%, 10\%, 15\%, 25\%\}$, start from the same retrieved sequence.
    \item Perform five rounds of masking and infilling. In each round, randomly mask a fraction $\rho$ of the residue positions in the current sequence and fill them using amino acids with the highest probability from ESM-2 (650M parameters). Use the updated sequence as the input to the next round.
    \item Score the four final variants with ProTrek and select the example that has the highest score.
\end{enumerate}
This procedure modifies approximately 23\% of residues on average (as measured by sequence identity between the infilled and retrieved sequences), while largely preserving the structural scaffold, with an average TM-score of 0.82 between the corresponding structures.

\label{sec:mcmc}
\noindent\textbf{MCMC Optimization.}
As a stronger retrieval-augmented baseline, we apply Metropolis--Hastings MCMC \citep{10.1093/biomet/57.1.97} starting from the retrieved sequence $s^*$, using the ProTrek score as the energy function.
At each step, we propose a single random amino acid substitution and accept or reject based on the Metropolis criterion with simulated annealing (initial temperature 1.0, final temperature 0.01).
We evaluate variants with 50 steps.

\subsection{Generative Baselines}
\label{sec:baselines}

\textbf{ProDVa}~\citep{prodva} uses a dynamic vocabulary of protein fragments for autoregressive text-to-sequence generation.
We use the publicly released model and generate one sequence per prompt. We use the corresponding checkpoints to evaluate on the \dataset{Mol-Instructions} and \dataset{CAMEO} datasets.

\noindent\textbf{Pinal}~\citep{pinal} first generates protein structure representations from text with a 1.2B-parameter model, then translates those structures to sequences via SaProt-T~\citep{pinal, su2024saprot}.

Following the original paper's setting, we generate 50 candidates per prompt and select the best by the combined structure and sequence log-probability, except for the sequence novelty analysis where we also test 10 candidates.

\subsection{Evaluation Metrics}
\label{sec:metrics}

\textbf{ProTrek Score.}
Our primary metric is the ProTrek \citep{su2024protrek} text-sequence alignment score.
Following ProDVa, we compute the ProTrek score without temperature scaling: $\text{score} = \cos(\mathbf{e}_t, \mathbf{e}_s) \times 100$, where $\mathbf{e}_t$ and $\mathbf{e}_s$ are the text and sequence embeddings from ProTrek (650M).
This metric is intended to estimate how well the generated sequence matches the functional description.

\noindent\textbf{Predicted Structural Quality.}
We use the predicted local distance difference test (pLDDT) from ESMFold2-Fast 2026-05~\citep{Candido2026.06.03.729735}
to assess the structural plausibility of generated sequences. Higher pLDDT scores indicate greater confidence in the predicted local structure.
A threshold of 70 identifies reasonably confident regions with a generally correct backbone~\citep{tunyasuvunakool2021af2}.

\noindent\textbf{Sequence Novelty.}
We search generated sequences against the cluster representative proteins from UniRef50 (release 2026\_01)~\citep{uniref} using MMseqs2 v13.45111~\citep{mmseqs2} with sensitivity 7.5, an E-value threshold of $10^{-3}$, and max-seqs 10 to quantify similarity to known proteins.
We report the top-1 hit percent identity and the fraction of sequences with $<$30\% identity (novel proteins).
We search UniRef50 instead of UniRef100, and UniRef100 may produce even higher sequence similarity to known proteins and fewer novel proteins than the statistics we report.

\subsection{Datasets}

\textbf{Mol-Instructions.}
Following ProDVa~\citep{prodva}, we evaluate on the protein-design split of \dataset{Mol-Instructions}~\citep{molinst}, which contains 171,089 training, 19,010 validation, and 5,876 test instruction-sequence pairs. Further exploration demonstrates that the sequence identities between the train and test sets do not satisfy the 50\% sequence identity rule, which will be discussed in Section~\ref{dataleakage}.

\noindent\textbf{CAMEO.}
We additionally adopt ProDVa's evaluation on a function-keyword-conditioned protein design benchmark derived from the Continuous Automated Model EvaluatiOn (\dataset{CAMEO}) benchmark~\citep{cameo}. ESM3~\citep{doi:10.1126/science.ads0018} curated 902 proteins from \dataset{CAMEO} targets released between May 1, 2020 and August 1, 2023, which served as a temporal test set in its evaluations. Starting from this set, ProDVa excluded proteins that lacked InterPro function keywords or were annotated only with the generic \texttt{Family} or \texttt{Homologous Superfamily} categories, yielding a test set of 507 proteins. Unlike the test set, the training and validation sets were constructed from Swiss-Prot proteins annotated with InterPro function keywords. This process yielded 412,562 examples, of which 20,629 (5\%) were randomly held out for validation and the remaining 391,933 were used for training.

\section{Results}
\label{sec:results}
\begin{tcolorbox}[
    enhanced, 
    colback=white,
    colframe=deepgreen, 
    boxrule=1pt,
    arc=5pt, 
    left=5pt, right=5pt, 
    top=5pt, bottom=5pt, 
    width=\linewidth 
]
\textbf{\textcolor{deepgreen}{Finding 1}}: \method{} Top-1 retrieval outperforms the evaluated generative models in ProTrek score on \dataset{Mol-Instructions} and remains competitive on \dataset{CAMEO}, while achieving near-reference pLDDT. ProTrek-guided refinement further improves alignment, but MCMC reduces pLDDT.
\end{tcolorbox}

\subsection{ProTrek Score}
\begin{figure}[tbh]
  \centering
  \includegraphics[width=\columnwidth]{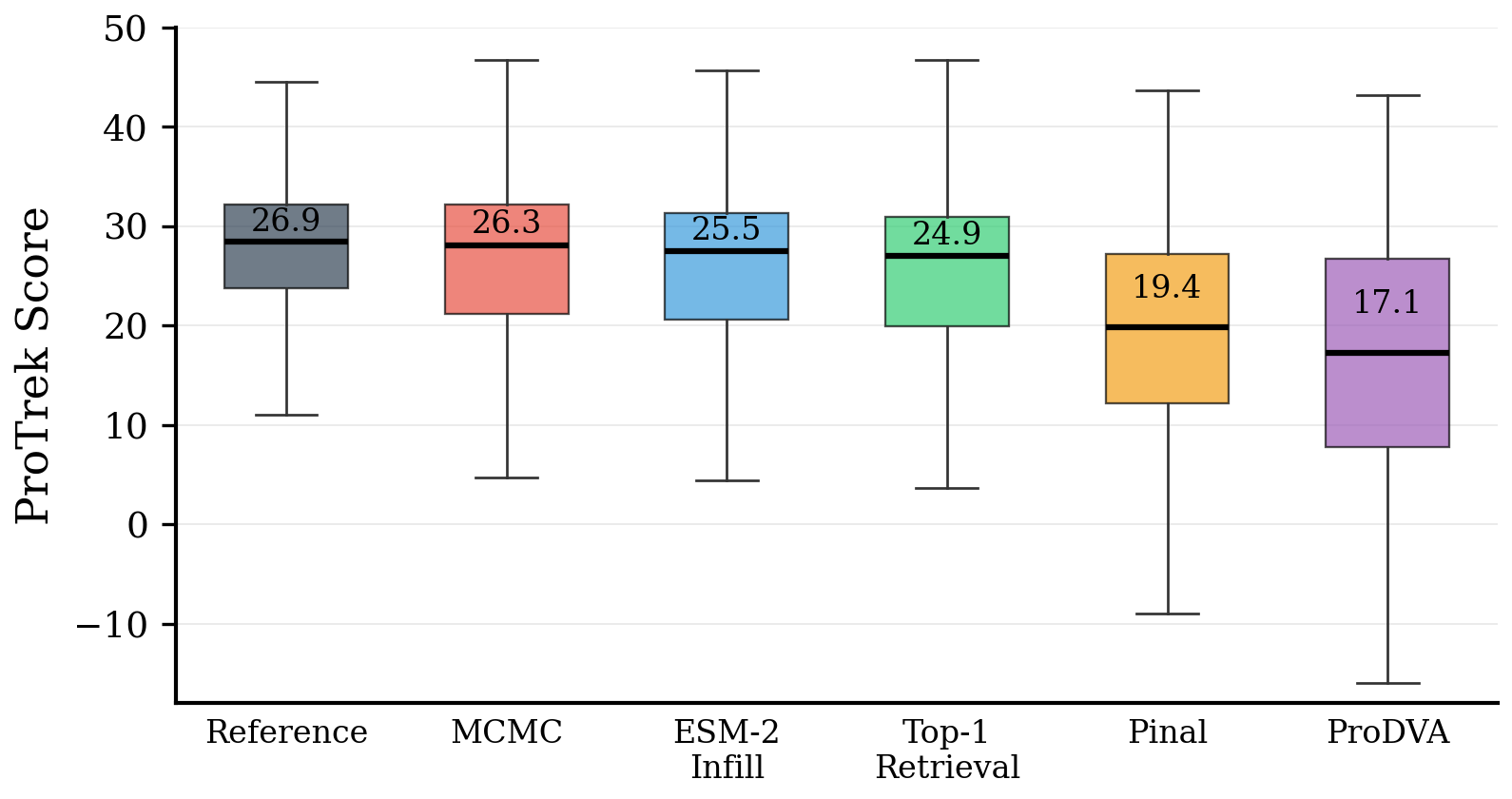}
  \caption{ProTrek score comparison on \dataset{Mol-Instructions} (5,876 samples). Retrieval-based methods consistently outperform generative methods.}
  \label{fig:main_comparison}
\end{figure}

We first compare all methods under the ProTrek score, which measures text-sequence alignment in the learned embedding space:
\begin{itemize}[leftmargin=*]
\item \textbf{Top-1 Retrieval substantially outperforms generation on \dataset{Mol-Instructions}.} Top-1 retrieval achieves a mean ProTrek score of 24.93, outperforming ProDVa by +7.86 and Pinal by +5.50 (Table~\ref{tab:main_swiss}, Figure~\ref{fig:main_comparison}). Simply retrieving a training protein with a similar annotation serves as a strong baseline in text-guided protein design. 
\item \textbf{Retrieved proteins can be further improved.} Optimizing the retrieved sequence, with access to the ProTrek scoring function, further improves the final score. ESM-2 infill's mean is 25.46, and MCMC optimization reaches 26.28, approaching the reference ground truth.
\item \textbf{Pinal performs better on keyword-based design}.
On \dataset{CAMEO}, MCMC achieves the highest ProTrek score, followed by Pinal (Table~\ref{tab:main_cameo}).
Unlike \dataset{Mol-Instructions}, which constructs its training and test sets with the same process, \dataset{CAMEO}'s test set may represent a different distribution than the training and validation sets.
The test set comes directly from \dataset{CAMEO}, whereas the training and validation sets were constructed by annotating Swiss-Prot proteins with InterPro keywords. Also, Pinal trained on 800M protein-keywords pairs, potentially boosting its performance on \dataset{CAMEO}.
\end{itemize}

\begin{table*}[tb]
\centering
\small
\caption{Performance on the \dataset{Mol-Instructions} test set (5,876 samples). ProTrek scores are computed over all 5,876 samples for every method, while $n$ indicates pLDDT coverage. Structure prediction fails on two ProDVa sequences due to sequence length.}
\label{tab:main_swiss}
\begin{tabular}{lccccccccc}
\Xhline{1.2pt}
\rowcolor{tableheadcolor!20}
& \multicolumn{3}{c}{\textbf{ProTrek score}} & \multicolumn{6}{c}{\textbf{pLDDT}} \\
\rowcolor{tableheadcolor!20}\textbf{Method} & \textbf{Mean} & \textbf{Median} & \textbf{Std} & n & \textbf{Mean} & \textbf{Median} & \textbf{Std} & \textbf{$\geq$70 (\%)} & \textbf{$\geq$90 (\%)}  \\
\Xhline{1.2pt}
\rowcolor{gray!10}Reference & 26.90 & 28.45 & 7.98 & 5,876 & 85.27 & 91.38 & 13.15 & 86.15 & 54.94 \\
\Xhline{1.2pt}
MCMC & 26.28 & 28.06 & 8.43 & 5,876&  82.68& 88.90& 14.12 & 82.66 & 43.75  \\
\rowcolor{gray!10}ESM-2 Infill & 25.46 & 27.46 & 8.51 & 5,876 & 84.78 & 90.54 & 12.88 & 85.01 & 52.21  \\
Top-1 Retrieval & 24.93 & 27.01 & 8.69 & 5,876 & 85.61 & 91.59&  12.84 & 87.30& 56.11 \\
\Xhline{1.2pt}
\rowcolor{gray!10}Pinal  & 19.43 & 19.86 & 9.42 & 5,876 & 88.02 & 92.20& 10.02 & 91.93 & 61.01 \\
ProDVa & 17.07 & 17.25 & 11.15 & 5,874 & 81.77 & 86.63 & 14.10 &  82.29 & 39.17\\
\Xhline{1.2pt}
\end{tabular}
\end{table*}

\begin{table*}[tb]
\centering
\small
\caption{Performance on \dataset{CAMEO} (507 samples, keywords-only). ProTrek scores are computed over all 507 samples for every method, while $n$ indicates pLDDT coverage. Nine of the 507 retrieved sequences exceed 2,000 amino acids and cause out-of-memory errors during structure prediction. ESM-2 Infill truncates sequences exceeding 1,022 amino acids while MCMC does not; for consistency, we report pLDDT for MCMC, ESM-2 Infill, and Top-1 Retrieval on the same 498 test queries. Structure prediction also fails on two ProDVa sequences due to sequence length.}
\label{tab:main_cameo}
\begin{tabular}{lccccccccc}
\Xhline{1.2pt}
\rowcolor{tableheadcolor!20}
& \multicolumn{3}{c}{\textbf{ProTrek score}} & \multicolumn{6}{c}{\textbf{pLDDT}} \\
\rowcolor{tableheadcolor!20}\textbf{Method} & \textbf{Mean} & \textbf{Median} & \textbf{Std} & n & \textbf{Mean} & \textbf{Median} & \textbf{Std} & \textbf{$\geq$70 (\%)} & \textbf{$\geq$90 (\%)}  \\
\Xhline{1.2pt}
\rowcolor{gray!10}Reference & 21.09 & 22.40 & 9.03 & 507 & 83.03&86.00&10.95&88.17&28.60  \\
\Xhline{1.2pt}
MCMC & 18.41 & 18.97 & 10.37 &  498&76.53& 79.69& 13.67 & 73.29 & 15.26 \\
\rowcolor{gray!10}ESM-2 Infill & 16.95 & 17.56 & 10.07& 498 &81.53&84.82&11.44&84.14&23.69 \\

Top-1 Retrieval & 15.56 & 15.93 & 10.21 & 498& 81.00 & 84.65& 12.61& 77.91 & 28.51 \\
\Xhline{1.2pt}
\rowcolor{gray!10}Pinal & 17.09 & 18.04 & 9.91 & 507 & 82.00 & 85.90 & 12.79 & 81.85 &39.25 \\
ProDVa & 11.81 & 10.41 & 9.52 & 505 & 77.36& 80.45&12.11& 77.82 & 9.70 \\ 
\bottomrule
\end{tabular}
\end{table*}

\subsection{Predicted Structural Quality (pLDDT)}

\begin{figure}[t]
  \centering
  \includegraphics[width=\columnwidth]{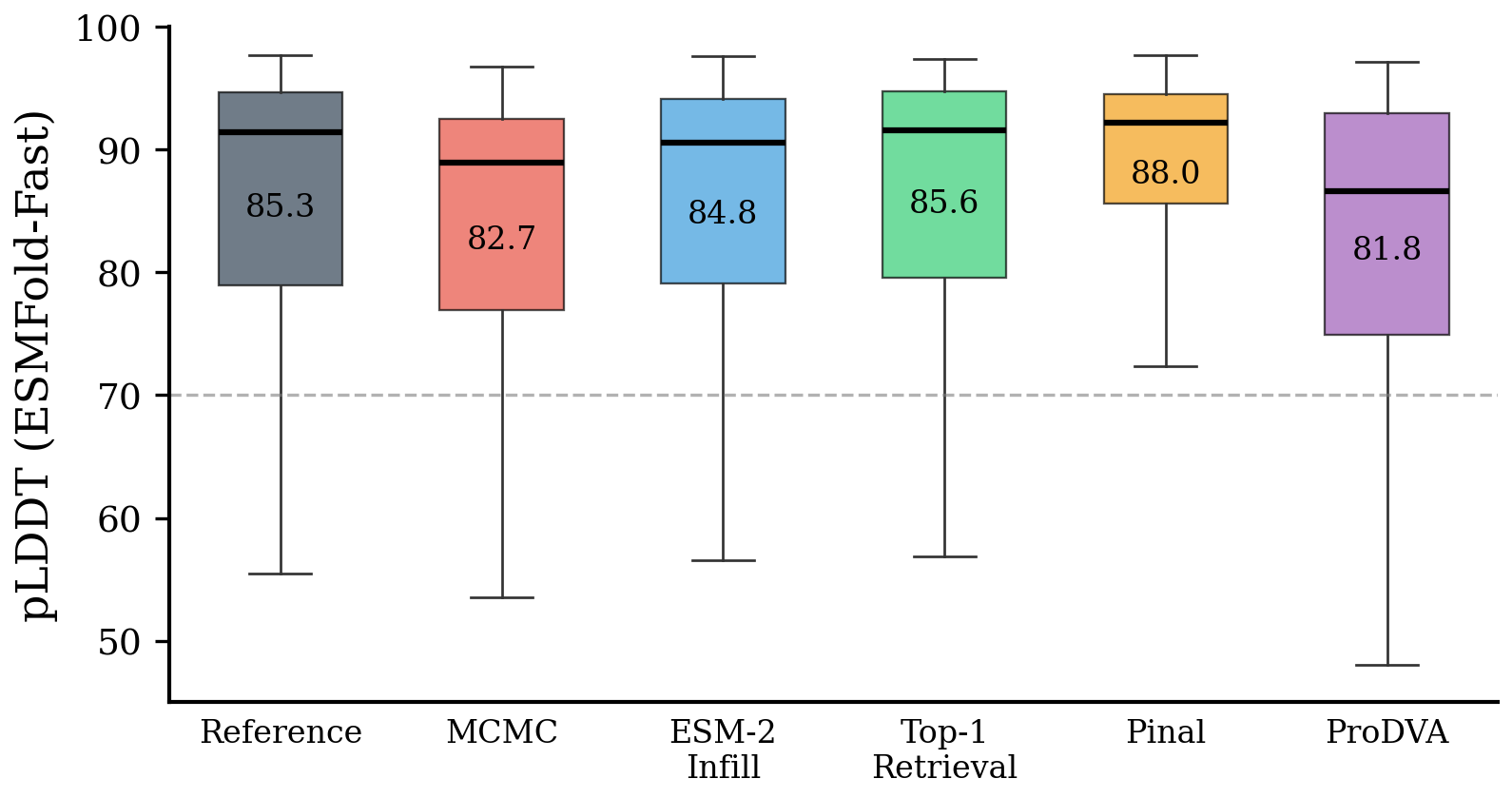}
  \caption{pLDDT distribution across methods on \dataset{Mol-Instructions}.  The dashed line marks the threshold for confident prediction (pLDDT$\geq$70).}
  \label{fig:plddt}
\end{figure}

All methods produce structurally plausible proteins on the \dataset{Mol-Instructions} dataset, but MCMC optimization degrades pLDDT (Table~\ref{tab:main_swiss}, Figure~\ref{fig:plddt}).
The other two retrieval-based methods achieve mean pLDDT scores indistinguishable from the ground truth reference. 
Notably, Pinal achieves the highest mean pLDDT of all methods (mean 88.02, with 91.93\% at least 70 pLDDT), likely because its SaProt-based sequence decoder is explicitly conditioned on predicted structures.
However, this high structural quality does not translate to better text-sequence alignment (mean ProTrek score 19.43 vs.\ 24.93 for Top-1). Even though ProDVa also retrieves proteins from the support set, it has a low average pLDDT.

\begin{tcolorbox}[
    enhanced, 
    colback=white,
    colframe=deepblue, 
    boxrule=1pt,
    arc=5pt, 
    left=5pt, right=5pt, 
    top=5pt, bottom=5pt, 
    width=\linewidth 
]
\textbf{\textcolor{deepblue}{Finding 2}}: \method{}ProTrek's contrastive text-sequence alignment may favor retrieval. The advantage persists at lower train-test similarity, where the evaluated generative models exhibit larger relative score declines.
\end{tcolorbox}

\subsection{Dataset and Model Structure in Retrieval Performance}
The strong performance of a retrieval baseline over dedicated generative models is surprising. We argue that it reflects both the intrinsic difficulty of text-conditioned protein design and the alignment between retrieval and the ProTrek-based evaluation protocol.

\begin{figure}[htb]
    \centering
    \includegraphics[width=1.0\linewidth]{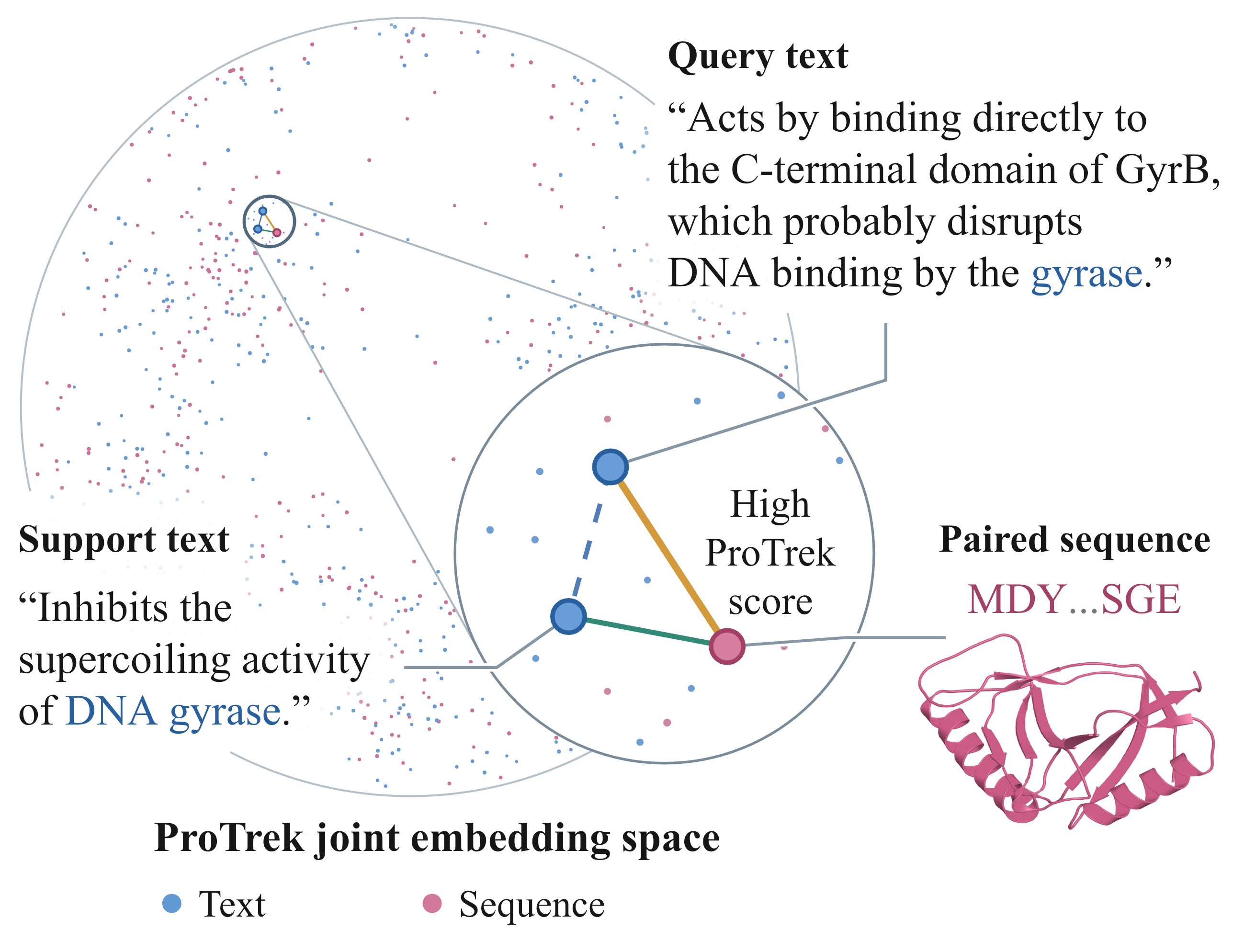}
    \caption{A simplified sketch of why Top-1 retrieval may produce high ProTrek scores. The PubMedBERT text embedding of the query text returns the most similar training set (support) text, whose paired sequence (shown in magenta) is returned as the matched training-set sequence. That same text pair tends to have high similarity in the ProTrek embedding space as well (dashed blue line). The ProTrek joint embedding is designed to have similar embeddings for that training set text and the corresponding training set protein sequence (green line). This pair of relationships can create a high ProTrek score between the query text and the retrieved sequence (yellow line). Embedding positions are illustrative.
    }
    \label{fig:pt-embedding}
\end{figure}

\noindent\textbf{Why ProTrek-based evaluation may favor retrieval.}
We hypothesize how the definition of the ProTrek score and construction of the retrieval baseline tend to yield high ProTrek scores for the retrieved sequences (Figure~\ref{fig:pt-embedding}).
Let $f_T$ and $f_S$ denote ProTrek's text and sequence encoders, and let $g$ denote the PubMedBERT text encoder in the retrieval baseline.
Given a textual test query $t_q$, the retrieval baseline returns the training sequence $s_i$ paired with the training instruction $t_i$ that satisfies $\argmax_{t_i} \cos(g(t_q), g(t_i))$.
In many cases there is good support for the query text, so $\cos(g(t_q), g(t_i))$ is high.
Although $g$ and $f_T$ are different encoders trained on different corpora, ProTrek initialized $f_T$ on the same PubMedBERT~\citep{pubmedbert} model family. 
We hypothesize that local semantic neighborhoods are partially preserved such that when $\cos(g(t_q), g(t_i))$ is high, $\cos(f_T(t_q), f_T(t_i))$ tends to be as well.
ProTrek is trained with a contrastive objective that maximizes the similarity of matched text-sequence pairs relative to unmatched pairs.
Thus, ProTrek likely produces a relatively high $\cos(f_T(t_i), f_S(s_i))$ for that matched pair. 
Together, these relationships provide a plausible explanation for why retrieved sequences tend to score highly under ProTrek evaluation $\cos(f_T(t_q), f_S(s_i))$.

\begin{table*}[t]
\centering
\small
\caption{ProTrek score on the 1,141 test sequences with max training sequence identity < 50\%. Diff columns show the absolute change and relative percentage compared to the full test set (Table~\ref{tab:main_swiss}).}
\label{tab:50identity}
\begin{tabular}{lccccc}
\Xhline{1.2pt}
\rowcolor{tableheadcolor!20}\textbf{Method} & \textbf{Mean} & $\mathbf{\Delta_{\mathrm{full}}}$ & \textbf{Median} & $\mathbf{\Delta_{\mathrm{full}}}$ & \textbf{Std} \\
\Xhline{1.2pt}
\rowcolor{gray!10}Reference & 27.37 & +0.48 (+1.8\%) & 28.75 & +0.31 (+1.1\%) & 8.20 \\
\Xhline{1.2pt}
MCMC & 24.78 & -1.50 (-5.7\%) & 26.31 & -1.75 (-6.3\%) & 8.75 \\
\rowcolor{gray!10}ESM-2 Infill & 23.90 & -1.56 (-6.1\%) & 25.56 & -1.90 (-6.9\%) & 8.75 \\
Top-1 Retrieval & 23.51 & -1.42 (-5.7\%) & 25.23 & -1.77 (-6.6\%) & 8.88 \\
\Xhline{1.2pt}
\rowcolor{gray!10}Pinal & 17.33 & -2.10 (-10.8\%) & 16.97 & -2.88 (-14.5\%) & 9.46 \\
ProDVa & 15.70 & -1.37 (-8.0\%) & 15.09 & -2.16 (-12.5\%) & 10.03 \\
\bottomrule
\end{tabular}
\end{table*}

\subsection{Train-test Similarity Impacts Performance}
\label{dataleakage}
In a previous protein captioning task, \citet{wu2025rethinking} showed the main performance of retrieval methods came from data leakage. After building an out-of-distribution dataset by using MMseqs2 clustering, the retrieval methods' performance dropped significantly. Motivated by this finding, we conduct a systematic investigation from both the sequence and text perspectives.

On the sequence side, we assess the sequence identity between test and training proteins using MMseqs2.
\dataset{Mol-Instructions} does not enforce the common 50\% sequence identity threshold during dataset splitting, resulting in substantial overlap.
Over half of the test proteins share more than 70\% sequence identity with training sequences. To mitigate this leakage, we filter out test proteins with at least 50\% sequence identity with any training sequence, reducing the test set to 1,141 examples (Table \ref{tab:50identity}).
Even under this stricter evaluation, retrieval-based methods continue to outperform generative methods by a large margin.

On the text side, to test whether retrieval's advantage is merely an artifact of easy, near-duplicate queries, we stratify test samples by PubMedBERT text-embedding similarity to their nearest training neighbor (Table~\ref{tab:stratified}).
Counterintuitively, in the hardest quartile, Top-1 retrieval remains strong with a mean ProTrek score of 22.54, whereas ProDVa achieves only 13.44 despite it being retrieval-based as well. This suggests that the retrieved sequence itself remains a useful solution, but converting retrieved proteins into fragments and regenerating a complete sequence through ProDVa can discard or distort the useful signal. Meanwhile, the gap between Top-1 retrieval and Pinal remains nearly constant across all quartiles.

\begin{table}[t]
\centering
\small
\caption{ProTrek score by difficulty quartile.} 
\label{tab:stratified}
\begin{tabular}{lcccc}
\Xhline{1.2pt}
\rowcolor{tableheadcolor!20}\textbf{Quartile} & \textbf{Reference} & \textbf{Top-1} & \textbf{Pinal} & \textbf{ProDVa}   \\ 
\Xhline{1.2pt}
\rowcolor{gray!10}Q1 (hardest) & 28.24 & 22.54 & 16.59 & 13.44  \\ 
Q2 & 26.68 & 25.16 & 19.76 & 15.69 \\ 
\rowcolor{gray!10}Q3 & 27.44 & 26.99 & 21.61 & 19.05 \\ 
Q4 (easiest) & 25.23 & 25.02 & 19.76 & 20.10\\ 
\Xhline{1.2pt}
\end{tabular}
\end{table}

\begin{tcolorbox}[
    enhanced, 
    colback=white,
    colframe=purple, 
    boxrule=1pt,
    arc=5pt, 
    left=5pt, right=5pt, 
    top=5pt, bottom=5pt, 
    width=\linewidth 
]
\textbf{\textcolor{purple}{Finding 3}}: \method{} The evaluated generative models exhibit limited novelty relative to UniRef50. Retrieval-based optimization lowers average sequence identity to known proteins but largely preserves the retrieved sequence neighborhood.
\end{tcolorbox}

\subsection{Generated Proteins Are Similar to Known Sequences}
Text–sequence alignment and structural quality do not capture an important goal of generative protein design: producing sequences that do not already exist. Retrieval is by construction confined to its support set, while a generative model could generalize to unseen cases.
In principle, generative methods should 
beat retrieval with respect to novelty.
Therefore, we search all generated sequences against UniRef50 cluster representatives using MMseqs2 (Table~\ref{tab:novelty}).

\begin{table}[t]
\centering
\small
\caption{Sequence novelty: Top-1 identity (ID) to UniRef50 on \dataset{Mol-Instructions}. $>$90\% and $<$30\% indicate the percentage of sequences above or below those ID thresholds. Sequences with non-canonical amino acids or length $<10$ are excluded.
}
\label{tab:novelty}
\begin{tabular}{lcccc}
\Xhline{1.2pt}
\rowcolor{tableheadcolor!20}\textbf{Method} & \textbf{Mean ID} & \textbf{$>$90\%} & \textbf{$<$30\%} & \textbf{No Hit} \\
\Xhline{1.2pt}
\rowcolor{gray!10}Reference & 80.3\% & 36.8\% & 0\% & 0.2\% \\
\Xhline{1.2pt}
Top-1 & 79.9\% & 35.0\% & 0\% & 0.3\% \\
\rowcolor{gray!10}ESM-2 Infill & 67.6\% & 3.7\% & 0\% & 1.4\% \\
MCMC & 72.4\% & 19.7\% & 0\% & 1.0\% \\
\Xhline{1.2pt}
\rowcolor{gray!10}Pinal (k=10) & 74.6\% & 19.5\% & 0.19\% & 1.6\% \\
Pinal (k=50) & 81.5\% & 34.8\% & 0.02\% & 0.7\% \\
\rowcolor{gray!10}ProDVa & 79.4\% & 37.5\% & 0.02\% & 2.3\% \\
\Xhline{1.2pt}
\end{tabular}
\end{table}

All methods produce sequences with 67-82\% mean sequence identity to known proteins, indicating that even generative approaches closely reproduce existing database entries.  Only Pinal (k=10) produces multiple proteins with low sequence identity ($<$30\% identity to UniRef50). This observation is consistent with Pinal's original claim that it can generalize to proteins outside the training distribution after data augmentation.
In contrast, the only sequence generated by ProDVa with $<$30\% identity has a ProTrek score of -10.35 and pLDDT of 54.06 and should not be considered a success.
However, Pinal's novelty decreases when k increases from 10 to 50. Pinal selects the candidate with the highest joint likelihood, and a larger candidate pool gives the selection more opportunities to favor natural protein patterns as Pinal utilizes SaProt, which was trained on UniRef50.
ESM-2 Infill achieves the lowest mean identity (67.6\%) due to masked residue substitutions, while ProDVa's database overlap is comparable to simple retrieval (79.4\% vs.~79.9\%). This is likely because ProDVa constructs candidates by applying InterProScan to retrieved sequences and reusing the identified domains or fragments. The 2.3\% of ProDVa outputs with no UniRef50 hit correspond to repetitive amino acids or motifs, or very short sequences.

We separately examine whether different Pinal rollouts concentrate in a single sequence neighborhood and whether retrieval-based refinement preserves the neighborhood of its starting sequence. For Pinal, we analyze 58,654 unique generated sequences with k=10 from 5,876 test queries. The median pairwise global sequence identity across the 10 rollouts per query is 19.83\%. 
Using the UniRef50 search protocol in Section~\ref{sec:metrics}, candidates map to at least two distinct top-hit representative sequences for 5,733/5,876 queries (97.57\%). Among 1,914 queries with qualifying UniRef50 hits for all ten candidates, the median number of distinct representatives is eight, and all ten candidates share one representative only in nine cases. In addition, we compare selected ESM-2 infill and MCMC-50 outputs with their Top-1 retrieval seeds to assess neighborhood retention after refinement.
Their median global sequence identities to the Top-1 retrievals are 79.34\% and 91.31\% respectively, and they have the same representative sequence with Top-1 retrieval 79.61\% and 92.87\% of the time.
The results suggest that even though retrieval-based refinement returns sequences with lower sequence identity toward UniRef50, they generally preserve the Top-1 retrieval sequence neighborhood. In contrast, different rollouts from Pinal can span multiple neighborhoods represented in UniRef50, which illustrates that within-query diversity can coexist with limited database novelty.

\section{Discussion}
\label{sec:discussion}
Our findings parallel the strengths of earlier retrieval-based methods for code completion~\citep{3327546.3327670} and image captioning~\citep{devlin2015exploringnearestneighborapproaches}.
In text-based protein understanding, \citet{wu2025rethinking} showed that retrieval outperforms fine-tuned LLMs, attributing part of the effect to data leakage. We observe a different pattern in text-guided protein design.
When evaluation is restricted to test proteins with less than 50\% sequence identity to the training set, performance decreases across all five methods.
However, retrieval continues to outperform both generative methods, and the retrieval-generation gap does not close.

Our results do not imply that text-guided generative protein design is futile.
Rather, they establish that current methods evaluated on current benchmarks do not consistently surpass retrieval.
To demonstrate genuine progress, future work should
(i) report retrieval baselines alongside generative results,  (ii) develop evaluation metrics that better capture functional protein properties beyond text-sequence alignment, and 
(iii) use wet-lab validation to assess functional activity (as Pinal, BioM3, and Prompteina have).

Mapping a natural language description directly to a protein sequence is a hard learning problem.
This task requires a model to (i) parse an abstract functional specification, (ii) resolve the one-to-many mapping from that specification to a vast space of biologically plausible sequences, and (iii) place its output in a region of sequence space that is simultaneously expressible, foldable, functional, and consistent with the input text.
These challenges led recent methods like Pinal, ProDVa, and ProtoCycle to approach the problem with multi-step algorithms that use structure generation, fragment retrieval, or tool calling as intermediate steps.

We provide effective and computationally-efficient baselines for text-guided protein design: retrieve the most similar training protein and optionally edit with ESM-2 masked infilling or MCMC to introduce variation. This pipeline achieves near-reference-level performance at a fraction of the cost of training and running large generative models.

The mean ProTrek score for our Top-1 retrieval baseline establishes an important reference point for text-conditioned protein generation.
Examining output sequence novelty further emphasizes areas for improvement on this design problem.
The baselines, metrics, and evaluation strategies we present will help provide evidence that future text-based protein design algorithms can generalize broadly.

\section*{Limitations}

Our evaluation relies on computational proxies (ProTrek score, pLDDT, sequence identity) rather than experimental validation of protein function.
It only uses ProTrek to assess whether a protein sequence aligns with the text prompt, not other metrics~\citep{lu_trion1_2026, novak_instructpro2_2026} such as those based on InterPro annotations~\citep{blum_interpro_2025}.
The retrieval baseline depends on having a large, well-annotated training corpus and will not generalize to prompts describing genuinely novel protein functions absent from databases like UniProt~\citep{uniprot2025}.
The ESM-2 Infill and MCMC methods directly optimize the ProTrek score.
They are useful reference points but create circularity with a ProTrek-based evaluation.
The \dataset{Mol-Instructions} benchmark may overestimate retrieval performance due to the distributional structure of protein databases.
More challenging benchmark datasets are needed.
We only evaluated a small subset of text-guided protein design algorithms to establish the importance of baselines and generalization assessment.
This study is not a systematic benchmarking effort.
We did not evaluate the larger 15.5B parameter version of Pinal, which was reported to perform better~\citep{pinal}.

\section*{Code and Dataset Availability}
Our code and the datasets we used are available at \url{https://github.com/gitter-lab/baseline_text_protein}.

\section*{LLM Usage}
We used GPT-5.6 Sol to suggest text rephrasing that was manually reviewed, provide critical feedback, and organize related work. We used Claude Code with Opus 4.6 in reproducing previous experiments and implementing our baseline methods, with all resulting outputs manually inspected by the authors. We used Codex with GPT-5.6 Sol to help organize and curate the code and experimental results for public release.

\section*{Acknowledgments}
This research was supported by a National Science Foundation award CHE 2226451, Jeanne M. Rowe, and a grant of access to OpenAI models through the ChatGPT for Academic Researchers program.

\bibliography{references}

\appendix

\end{document}